\documentclass[10pt,twocolumn,letterpaper]{article}

\usepackage[pagenumbers]{cvpr}      %

\usepackage{multirow}
\usepackage{colortbl}
\definecolor{oursblue}{rgb}{0.92,0.96,1.00}

\definecolor{cvprblue}{rgb}{0.21,0.49,0.74}
\usepackage[pagebackref,breaklinks,colorlinks,allcolors=cvprblue]{hyperref}

\def\confName{CVPR}
\def\confYear{2027}

\title{DINOv3.AVS: Aligning then Adapting DINOv3\\with Modality-Customized Experts for Audio-Visual Segmentation}

\author{
Miao Zhang \quad
Tianrui Hui \quad
Shaofei Huang \quad
Yaxiong Wang \\
Shengeng Tang \quad
Lechao Cheng \quad
Nan Pu \quad
Zhun Zhong \\[0.5em]
Hefei University of Technology \quad
}

\begin{document}
\maketitle
\begin{abstract}
Audio-Visual Segmentation (AVS) aims to identify and delineate
sounding objects in video frames according to the input audio.
Although DINOv3 provides strong dense visual representations,
directly adapting it with pixel-level segmentation supervision leaves its features weakly conditioned on sound and learns audio-visual correspondence only indirectly. We propose DINOv3.AVS, a progressive framework for adapting DINOv3 to AVS. First, we introduce a Modality-Customized Mixture-of-Experts (MCMoE) adapter that separates visual prior preservation, audio conditioning, and cross-modal interaction into visual, audio, and synergistic expert pathways. Their complementary outputs convert the original audio-agnostic DINOv3 visual features into audio-conditioned multimodal representations. Second, we design an Align-then-Adapt (ATA) strategy to decouple object-level correspondence learning from pixel-level segmentation adaptation. Its foreground alignment stage explicitly aligns sounding-region representations with matched audio using foreground contrastive and audio-conditioned margin objectives, followed by segmentation-oriented adaptation under dense AVS supervision. Extensive experiments on the AVSBench and VPO datasets show that our DINOv3.AVS achieves state-of-the-art performance.
\end{abstract}

\section{Introduction}

\begin{figure}[t]
    \centering
    \includegraphics[width=\columnwidth]{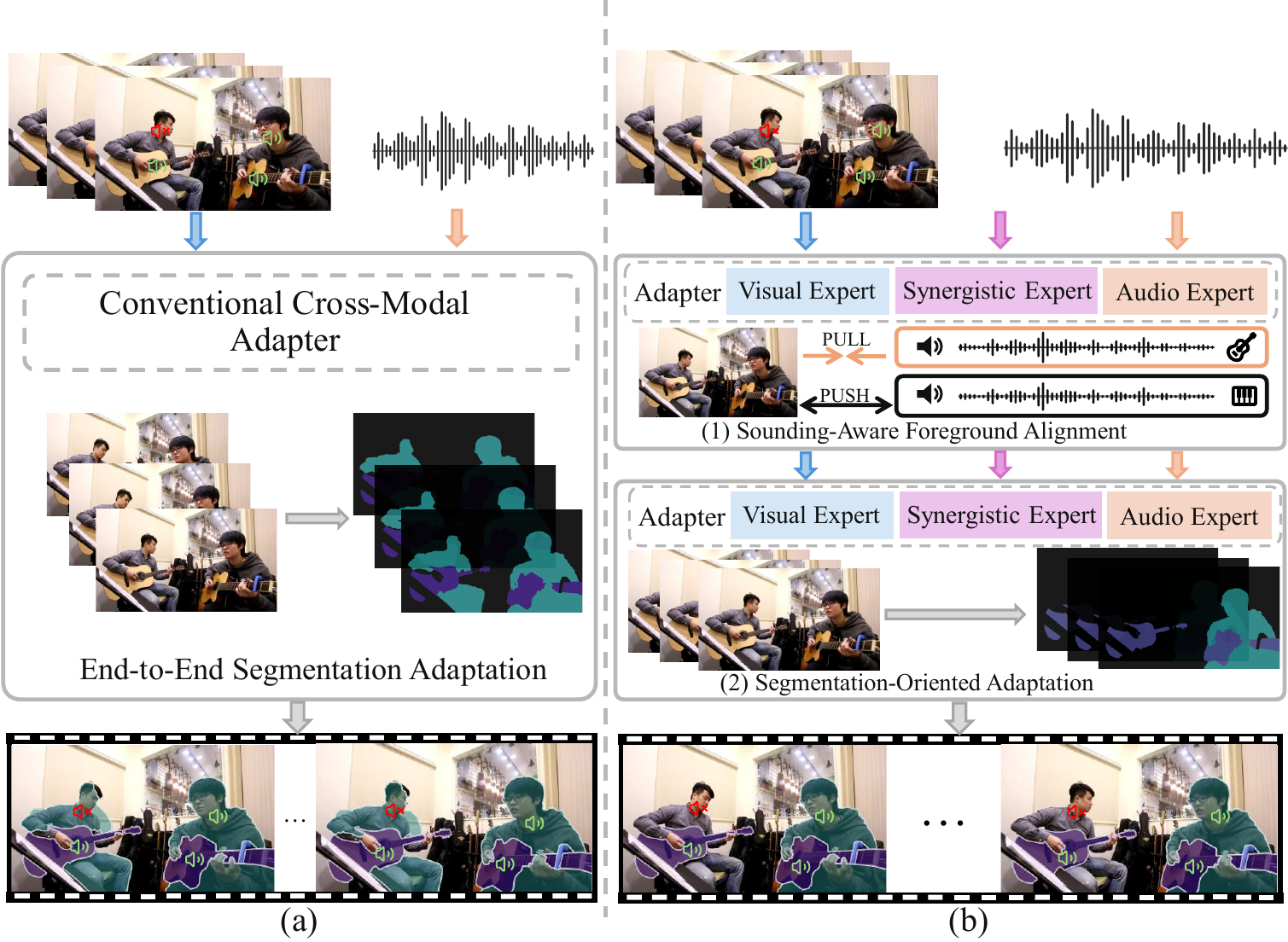}
    \captionsetup{skip=0pt}
    \caption{Conceptual comparison between (a) conventional end-to-end
    adaptation and (b) DINOv3.AVS. Conventional adaptation uses a
    shared cross-modal pathway and couples correspondence learning with
    mask prediction, resulting in visually dominated adaptation and
    weak audio conditioning. DINOv3.AVS instead employs
    modality-customized experts and an Align-then-Adapt strategy to
    provide dedicated modality modeling and decouple foreground
    alignment from segmentation adaptation, yielding more
    audio-constrained mask predictions.}
    \label{fig:introduction_comparison}
\end{figure}

Audio-Visual Segmentation (AVS)~\cite{zhou2022avs} aims to identify and segment sound-emitting objects within video frames according to the associated audio signal.
By linking acoustic events to their dense visual sources, AVS supports
potential applications in multimodal content
editing~\cite{liang2024language}, intelligent video
surveillance~\cite{zaheer2024clustering}, and autonomous robotic
systems~\cite{ju2026instruction}, \textit{etc}.
Unlike conventional image segmentation that segments objects or regions solely based on visual observations, AVS requires both identifying the exact objects that emit the given sound and delineating their spatial shape at the pixel level.
The former relies on reliable audio-visual correspondence, while the latter requires dense visual representations that preserve fine-grained spatial structure and boundary details.
This makes improving the quality of dense visual representations a natural direction for advancing the performance of the AVS task.

Recent progress in self-supervised vision foundation models~\cite{caron2021emerging,oquab2024dinov2} has yielded highly transferable visual representations for diverse downstream tasks.
Among them, DINOv3~\cite{simeoni2025dinov3} provides enhanced feature locality and correspondence, making it well suited to dense prediction tasks such as semantic segmentation~\cite{simeoni2025dinov3}.
This alignment between the representational strengths of DINOv3 and the visual requirements of AVS motivates us to investigate how DINOv3 can be effectively adapted for sounding object identification and segmentation in the AVS task.

However, naively adopting DINOv3 as the visual backbone of an existing AVS model and adapting it solely through segmentation supervision does not fully exploit its pretrained representations.
This limitation primarily arises from two issues.
First, although the visual priors of DINOv3 excel at capturing object structures and boundaries, its representations are inherently audio-agnostic.
Under conventional cross-modal adaptation, the model tends to rely heavily on these strong priors and yields visually plausible predictions without sufficiently exploiting the audio clues.
Consequently, the features produced by DINOv3 remain weakly related to the current sound, reducing the influence of audio on the final predictions.
Second, AVS jointly involves two objectives at different levels, namely object-level audio-visual correspondence learning and pixel-level mask prediction.
However, conventional end-to-end segmentation training couples these two objectives under a single pixel-level segmentation loss.
Such supervision directly optimizes mask accuracy but constrains audio-visual correspondence indirectly. 
Thus, the model may fail to establish a reliable association between the audio and its visual source, undermining both sound-source identification and subsequent pixel-level segmentation.

To address these issues, we propose \textbf{DINOv3.AVS}, whose conceptual
differences from conventional end-to-end adaptation are illustrated
in Figure~\ref{fig:introduction_comparison}.
For the first issue, we introduce a \textbf{Modality-Customized Mixture-of-Experts (MCMoE)} adapter that assigns visual prior preservation, audio conditioning, and audio-visual interaction modeling separately to visual, audio, and synergistic expert pathways, rather than forcing these heterogeneous functions into a shared transformation.
Visual experts operate on DINOv3 features to retain the object structure and fine-grained spatial details encoded by the pretrained backbone.
Audio experts transform audio features into sound condition cues, while synergistic experts operate on fused audio-visual features to model cross-modal interactions.
Their complementary outputs are then fused and injected into the frozen DINOv3 backbone, progressively converting its audio-agnostic visual features into audio-conditioned multimodal representations.
MCMoE thus preserves the dense visual priors of DINOv3 while enabling the audio to provide stronger guidance for the segmentation predictions.

For the second issue, we propose the \textbf{Align-then-Adapt (ATA)} training strategy, which explicitly aligns the input audio with visual representations of sounding regions before segmentation training, thereby decoupling object-level audio-visual correspondence learning from pixel-level segmentation adaptation.
The first stage, termed Sounding-Aware Foreground Alignment, restricts audio-visual alignment to sounding foreground regions to reduce interference from acoustically irrelevant background regions.
To achieve this, a foreground contrastive loss pulls each sounding-foreground representation toward its paired audio and away from mismatched audio in a batch.
An audio-conditioned margin loss further requires the foreground response to the matched audio to exceed a globally-sampled mismatched audio by a margin.
Together, these two losses provide direct discriminative supervision for foreground-centered audio-visual correspondence learning.
Upon the learned correspondence, the second stage, termed Segmentation-Oriented Adaptation, leverages pixel-level AVS supervision to predict the masks of sound-emitting objects.
ATA thus turns audio-visual correspondence from an implicit by-product of segmentation supervision into an explicit pre-alignment objective, providing a stronger basis for subsequent pixel-level adaptation.

Our main contributions are summarized as follows:
(1) We introduce a Modality-Customized Mixture-of-Experts (MCMoE) adapter that assigns visual prior preservation, audio conditioning, and audio-visual interaction modeling to visual, audio, and synergistic experts respectively, thereby transforming the audio-agnostic features of DINOv3 into audio-conditioned multimodal representations.
(2) We propose an Align-then-Adapt (ATA) training strategy that explicitly learns foreground audio-visual correspondence before pixel-level segmentation adaptation, decoupling object-level correspondence learning from mask prediction.
(3) By integrating MCMoE and ATA into a unified framework, our DINOv3.AVS achieves state-of-the-art performance on both AVSBench and VPO datasets, demonstrating the effectiveness of the proposed approach.

\begin{figure*}[t]
    \centering
    \includegraphics[width=\textwidth]{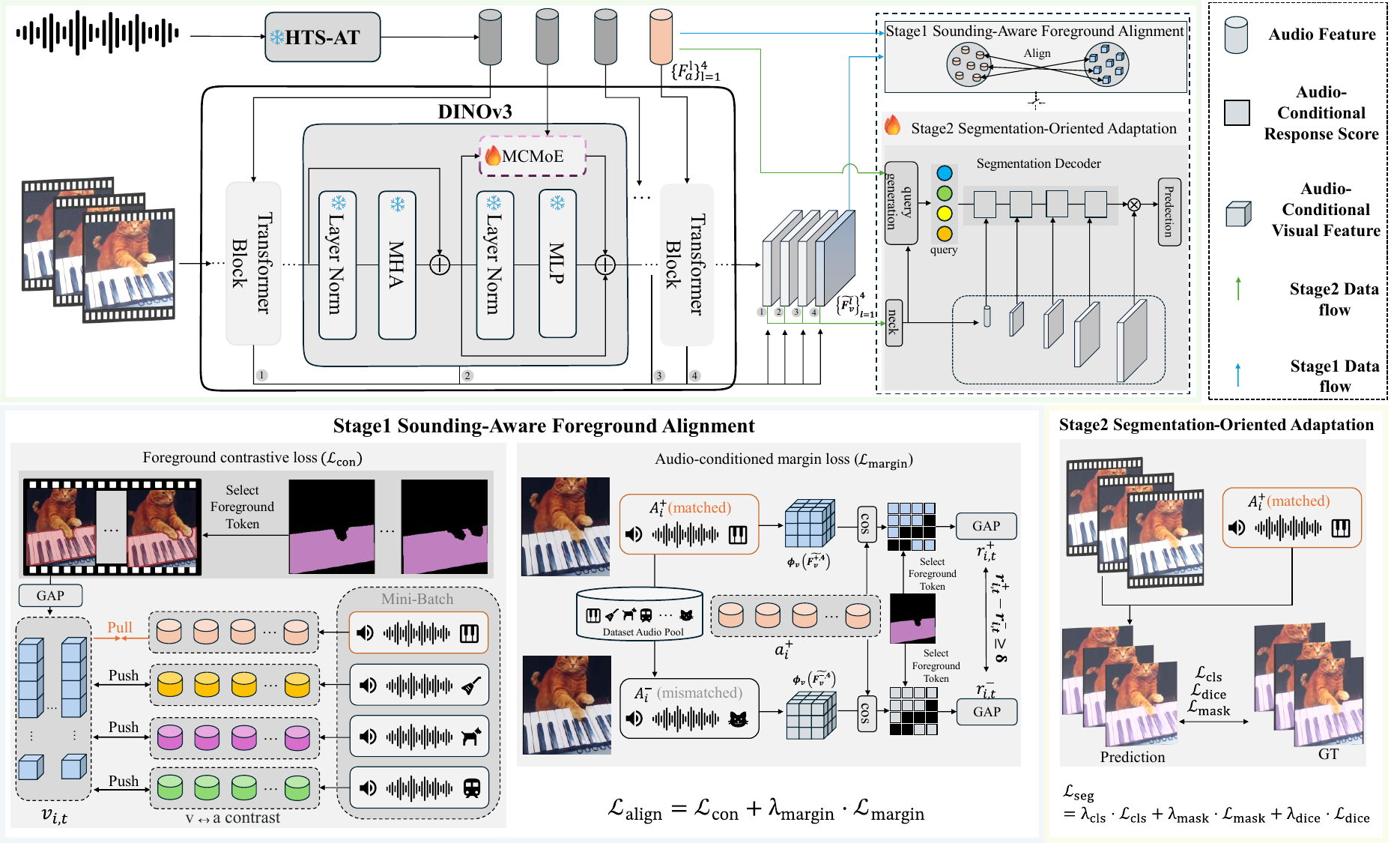}
    \captionsetup{skip=0pt}
    \caption{
    Overview of our proposed DINOv3.AVS framework. At four DINOv3 stages, MCMoE constructs visual, visual-indexed audio, and synergistic source features and processes them with the corresponding expert groups to adapt the frozen visual representations. Building on MCMoE, our Align-then-Adapt (ATA) strategy first performs Sounding-Aware Foreground Alignment with matched and mismatched audio, followed by Segmentation-Oriented Adaptation under pixel-level supervision.
    }
    \label{fig:framework}
\end{figure*}

\section{Related Works}
\subsection{Audio-Visual Segmentation}
Audio-Visual Segmentation (AVS)~\cite{zhou2022avs,zhou2025audio} aims to identify and segment sound-emitting objects according to the associated audio.
Early methods~\cite{zhou2022avs,pan2022wnet} mainly fuse audio embeddings with multi-scale visual features before mask prediction, while recent approaches increasingly adopt query-based mask classification frameworks~\cite{mask2former}.
CATR~\cite{li2023catr} employs audio-conditioned queries for spatiotemporal modeling, AVSegFormer~\cite{gao2024avsegformer} combines dense audio-visual interaction with sparse query decoding, and COMBO~\cite{yang2024cooperation} models multi-order bilateral relations.
VCT~\cite{huang2025revisiting} further introduces vision-derived queries to preserve fine-grained visual details.
Other studies exploit unlabeled frames~\cite{liu2024unlabeled} or analyze dataset bias and audio dependence~\cite{li2026truly}.
Unlike these methods that typically learn audio-visual correspondence and mask prediction jointly under pixel-level supervision, our ATA strategy explicitly aligns audio with sounding foreground representations before segmentation adaptation.

\subsection{Self-Supervised Vision Foundation Models}
Self-supervised vision models learn transferable representations through contrastive learning~\cite{he2020moco}, self-distillation~\cite{caron2021emerging}, and masked image modeling~\cite{he2022masked,zhou2022ibot}.
DINO~\cite{caron2021emerging} reveals emergent object-level grouping and spatial correspondence in self-distilled Transformer features, which have been widely exploited for dense prediction.
LOST~\cite{simeoni2021lost} and TokenCut~\cite{wang2022tokencut} discover foreground objects from patch affinities, while STEGO~\cite{hamilton2022stego} leverages semantic correspondences in pretrained features for unsupervised segmentation.
DINOv2~\cite{oquab2024dinov2} improves representation transferability through large-scale data curation and training, and DINOv3~\cite{simeoni2025dinov3} introduces Gram anchoring to preserve dense feature quality during long training.
However, these image-pretrained foundation models remain audio-agnostic.
We therefore adapt DINOv3 to AVS while preserving its visual priors and introducing explicit audio conditioning and audio-visual interaction.

\section{Method}
The overall framework of DINOv3.AVS is illustrated in upper part of Figure~\ref{fig:framework}.
Given an input video $\mathbf{V}\in\mathbb{R}^{T\times H\times W\times 3}$ with $T$ frames and its matched audio clip $\mathbf{A}$, AVS aims to produce the sounding-object masks $\mathbf{Y}\in\mathbb{R}^{T\times H\times W\times K}$, where $K$ is the number of semantic categories ($K=1$ for category-agnostic settings, \textit{i.e.}, S4 and MS3).
The video frames and audio clip are first encoded by a frozen DINOv3 visual backbone and a frozen HTS-AT~\cite{htsat} audio encoder to extract
four levels of intermediate visual and audio features, respectively.
After removing the special tokens and reshaping the patch tokens, the
visual features are denoted by $\{\mathbf{F}_{v}^{\ell}\}_{\ell=1}^{4}$, where $\mathbf{F}_{v}^{\ell}\in\mathbb{R}^{T\times H_p\times W_p\times C_v}$. 
Here $H_p=H/P$, $W_p=W/P$, $P=16$ is the patch size, and $C_v$ is the channel number.
The hierarchical audio features are denoted by $\{\mathbf{F}_{a}^{\ell}\}_{\ell=1}^{4}$, where $\mathbf{F}_{a}^{\ell} \in\mathbb{R}^{T\times H_a^{\ell}\times W_a^{\ell}\times C_a^{\ell}}$, $H_a^{\ell}$ and $W_a^{\ell}$ denote the spatial shape of the $\ell$-th audio feature, and $C_a^{\ell}$ denotes its channel number.
For each level $\ell$, a Modality-Customized Mixture-of-Experts (MCMoE) adapter is attached to process the visual feature $\mathbf{F}_{v}^{\ell}$ and its matched audio feature $\mathbf{F}_{a}^{\ell}$, generating an audio-conditioned residual that updates the current visual feature before they are propagated through the subsequent frozen Transformer blocks.
The updated 4 levels of visual feature $\{\widetilde{\mathbf{F}}_{v}^{\ell}\}_{\ell=1}^{4}$ and the deepest audio feature $\mathbf{F}_{a}^{4}$ are then fed into a query-based segmentation decoder to predict the segmentation masks.

In the lower part of Figure~\ref{fig:framework}, DINOv3.AVS is optimized with our Align-then-Adapt (ATA) strategy.
The first sounding-aware foreground alignment stage uses sounding foreground mask or bounding-box annotations together with the deepest visual and audio features to directly supervise foreground audio-visual correspondence and optimize the MCMoE adapters only.
The second segmentation-oriented adaptation stage further jointly optimizes the MCMoE adapters and segmentation decoder under pixel-level AVS supervision.

\subsection{Modality-Customized Mixture-of-Experts}
\label{sec:mcmoe}

\begin{figure}[t]
    \centering
    \includegraphics[width=\columnwidth]{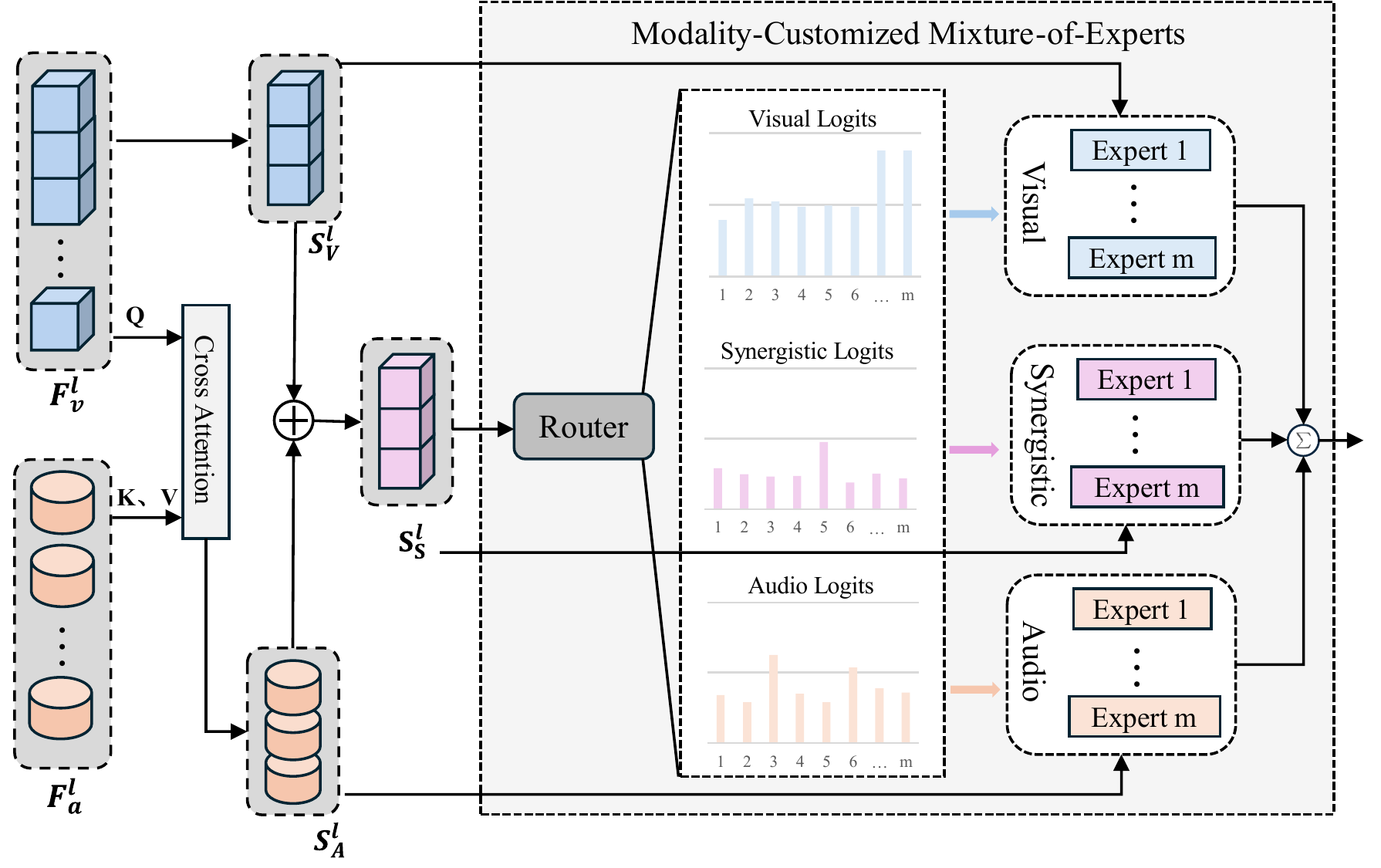}
    \captionsetup{skip=0pt}
    \caption{Detailed architecture of MCMoE. Three specialized expert groups process visual, visual-indexed audio, and synergistic source features, respectively. A shared router predicts routing logits for all experts, and the resulting weighted expert outputs are fused with the visual-indexed audio feature as adaptation residual.}
    \label{fig:mcmoe}
\end{figure}

The detailed architecture of MCMoE is illustrated in Figure~\ref{fig:mcmoe}.
At each selected DINOv3 Transformer block, MCMoE constructs visual, audio, and synergistic source features and processes them with three corresponding modality of expert groups.
At the $\ell$-th adaptation stage, the visual and audio features are first projected to the same dimension.
We omit the layer index $\ell$ in this section for ease of explanation.
Taking the visual tokens as query to retrieve relevant acoustic information from the audio features, we obtain the visual-indexed audio features as $\widetilde{\mathbf{F}}_{a}=\operatorname{CA}(\mathbf{F}_{v},\mathbf{F}_{a},\mathbf{F}_{a})$,
where $\operatorname{CA}(\cdot)$ denotes cross-attention. 
The source features of the three modality experts are then constructed as 
$\mathbf{S}_{V}=
\operatorname{LN}(
\mathbf{F}_{v})$,
$\mathbf{S}_{A}
=
\operatorname{LN}(
\widetilde{\mathbf{F}}_{a})$, and
$\mathbf{S}_{S}
=
\operatorname{LN}(
\mathbf{F}_{v}
+\widetilde{\mathbf{F}}_{a})$.

The experts are divided into visual, audio, and synergistic groups, denoted by $\{\mathcal{E}_{V}^{e}\}_{e=1}^m$, $\{\mathcal{E}_{A}^{e}\}_{e=1}^m$, and $\{\mathcal{E}_{S}^{e}\}_{e=1}^m$, respectively, where $m$ denotes the number of experts.
Each group processes its corresponding source representation.
The $e$-th expert in group $g\in\{V,A,S\}$ is implemented as a low-rank residual transformation:
\begin{equation}
\mathcal{E}_{g}^e
\left(\mathbf{S}_{g}\right)
=
\mathbf{W}_{\mathrm{up},g}^{e}
\mathbf{W}_{\mathrm{down}}
\mathbf{S}_{g}
~~
g\in\{V,A,S\},
\label{eq:mcmoe_expert}
\end{equation}
where the down-projection is shared across all expert groups, while
the up-projection is expert-specific.
To determine the contribution of each expert, a shared router takes the synergistic representation $\mathbf{S}_{S}$ as input and jointly predicts routing logits for all groups of experts:
\begin{equation}
\left(\mathbf{Z}_V,\mathbf{Z}_A,\mathbf{Z}_S\right)
=
\mathcal{R}\left(\mathbf{S}_{S}\right),
\label{eq:mcmoe_router_logits}
\end{equation}
where $\mathbf{Z}_g=\{z_g^e\}\in\mathbb{R}^{m}$ and $\mathcal{R}(\cdot)$ denotes the router.
The routing weights are obtained by applying a positive activation and normalizing over all experts:
\begin{equation}
\pi_{g}^e
=
\frac{
\rho\!\left(z_{g}^{e}\right)
}{
\sum_{\substack{g'\in\{V,A,S\}\\1\leq j\leq m}}
\rho\!\left(z_{g'}^{j}\right)
},~~
\rho(z_{g}^{e})=
\sqrt{\operatorname{sp}(z_{g}^{e}/\tau_r)},
\label{eq:mcmoe_router}
\end{equation}
where $\operatorname{sp}(\cdot)$ denotes the softplus function and
$\tau_r$ is the routing temperature.
The outputs of all expert groups are fused to form the adaptation
residual:
\begin{equation}
\Delta\mathbf{F}_{v}
=
\widetilde{\mathbf{F}}_{a} + \sum_{g\in\{V,A,S\}}
\sum_{e=1}^{m}
\pi_g^{e}\mathcal{E}_{g}^{e}
\left(
\mathbf{S}_{g}^{e}
\right).
\label{eq:mcmoe_aggregation}
\end{equation}

The resulting residual is injected into the visual stream:
\begin{equation}
\widetilde{\mathbf{F}}_{v}
=
\mathbf{F}_{v}
+
\gamma_{\mathrm{m}}
\Delta\mathbf{F}_{v},
\label{eq:mcmoe_output}
\end{equation}
where $\gamma_{\mathrm{m}}$ denotes the residual scaling factor of the adapter.
The updated visual features are propagated through the subsequent frozen DINOv3 blocks.

\subsection{Align-then-Adapt Training Strategy}
\label{sec:ata}

DINOv3.AVS is trained using the proposed Align-then-Adapt strategy, which first learns foreground audio-visual correspondence by optimizing MCMoE and then jointly adapts MCMoE and the segmentation decoder under pixel-level AVS supervision.
DINOv3 and HTS-AT remain frozen in both stages.
During inference, only the matched video-audio pair is required.

\noindent\textbf{Stage 1: Sounding-Aware Foreground Alignment}
\label{sec:safa}

In this stage, the deepest MCMoE updated visual features and audio features are involved for audio-visual correspondence learning.
The masks of sounding objects are also used to indicate foreground regions.
For datasets with bounding box annotations only, we convert the annotated boxes into coarse foreground masks.
As shown in the lower part of Figure~\ref{fig:framework}, two complementary objectives are designed in this stage.

\textbf{Foreground contrastive loss.}
This loss is computed within each mini-batch of $B$ videos, each containing $T$ frames.
Let $i$ and $t$ denote the video and frame indices respectively. 
We first project the visual features
$\widetilde{\mathbf{F}}_{v,i,t}^{4}$ using $\phi_v(\cdot)$, while
globally pooling the audio features $\mathbf{F}_{a,i}^{4}$ before
projecting them using $\phi_a(\cdot)$ into the shared embedding space.
The foreground visual embedding
$\mathbf{v}_{i,t}\in\mathbb{R}^{d}$ and clip-level audio embedding
$\mathbf{a}_{i}\in\mathbb{R}^{d}$ are obtained as:
\begin{equation} \mathbf{v}_{i,t} = \mathcal{G}_{\mathbf{M}_{i,t}} \left( \phi_v( \widetilde{\mathbf{F}}^4_{v,i,t}) \right),\mathbf{a}_{i} = \phi_a\left(\mathcal{G}(\mathbf{F}_{a,i}^{4}) \right), \label{eq:safa_embeddings} \end{equation}
where $\mathbf{M}_{i,t}\in\{0,1\}^{H_p\times W_p}$ denotes the binary foreground mask, $\mathcal{G}_{\mathbf{M}_{i,t}}$ denotes average pooling over the foreground patch tokens indicated by $\mathbf{M}_{i,t}$, and $\mathcal{G}$ denotes global average pooling over the audio tokens.

For each foreground visual embedding $\mathbf{v}_{i,t}$, the audio embedding $\mathbf{a}_{i}$ from the same video is treated as the positive, while audio from the other videos serve as in-batch negatives.
The visual-to-audio objective is formulated as
\begin{equation}
\mathcal{L}_{v\rightarrow a}
=
-\frac{1}{BT}
\sum_{i=1}^{B}
\sum_{t=1}^{T}
\log
\frac{
\exp\!\left(
s(\mathbf{v}_{i,t},\mathbf{a}_{i})/\tau_c
\right)
}{
\sum_{j=1}^{B}
\exp\!\left(
s(\mathbf{v}_{i,t},\mathbf{a}_{j})/\tau_c
\right)
},
\label{eq:safa_v2a}
\end{equation}
where $s(\cdot,\cdot)$ denotes cosine similarity and $\tau_c$ is the
contrastive temperature.
Conversely, each audio embedding treats the foreground embeddings
from all $T$ frames of the same video as positives:
\begin{equation}
\mathcal{L}_{a\rightarrow v}
=
-\frac{1}{B}
\sum_{i=1}^{B}
\log
\frac{
\sum_{t=1}^{T}
\exp\!\left(
s(\mathbf{a}_{i},\mathbf{v}_{i,t})/\tau_c
\right)
}{
\sum_{j=1}^{B}
\sum_{u=1}^{T}
\exp\!\left(
s(\mathbf{a}_{i},\mathbf{v}_{j,u})/\tau_c
\right)
}.
\label{eq:safa_a2v}
\end{equation}
The bidirectional foreground contrastive loss is defined as:
\begin{equation}
\mathcal{L}_{\mathrm{con}}
=
\frac{1}{2}\left(
\mathcal{L}_{v\rightarrow a}
+
\mathcal{L}_{a\rightarrow v}
\right).
\label{eq:safa_contrastive}
\end{equation}

\textbf{Audio-conditioned margin loss.}
For each video $i$, we additionally sample a mismatched audio clip
$\mathbf{A}_{i}^{-}$ from the dataset-level audio pool.
Its hierarchical features are extracted in the same manner as those of the matched audio.
By separately pairing each video with its matched audio and a mismatched audio clip and processing the two pairs through the shared MCMoE adapters, we obtain the deepest adapted visual features $\widetilde{\mathbf{F}}_{v,i,t}^{+,4}$ and
$\widetilde{\mathbf{F}}_{v,i,t}^{-,4}$ respectively.

Using matched audio embedding $\mathbf{a}_{i}^{+}=\phi_a(\mathcal{G}(\mathbf{F}_{a,i}^{+,4}))$ as a common reference, we compute the foreground response under each audio
condition as:
\begin{equation}
r_{i,t}^{\pm}
=
\mathcal{G}_{\mathbf{M}_{i,t}}
\left[
s\left(
\phi_v\left(
\widetilde{\mathbf{F}}_{v,i,t}^{\pm,4}
\right),
\mathbf{a}_{i}^{+}
\right)
\right],
\label{eq:safa_response}
\end{equation}
where the cosine similarity is computed at each visual patch and then
averaged over the foreground region.
The similarity conditioned on matched audio is required to exceed that
conditioned on mismatched audio by a margin $\delta$:
\begin{equation}
\mathcal{L}_{margin}
=
\frac{1}{BT}
\sum_{i=1}^{B}
\sum_{t=1}^{T}
\max(0,
\delta-
\left(
r_{i,t}^{+}-r_{i,t}^{-}
\right)).
\label{eq:safa_margin}
\end{equation}
This loss explicitly encourages the adapted visual representation to respond differently when the provided audio condition is changed.

The overall objective for the first stage is: 
\begin{equation}
\mathcal{L}_{\mathrm{align}}
=
\mathcal{L}_{\mathrm{con}}
+
\lambda_{margin}\mathcal{L}_{\mathrm{margin}},
\label{eq:safa_total}
\end{equation}
where $\lambda_{margin}$ denotes the loss coefficient.

\noindent\textbf{Stage 2: Segmentation-Oriented Adaptation}
\label{sec:soa}

In this stage, MCMoE is initialized with the parameters learned during the foreground alignment stage and jointly optimized with the segmentation decoder using
only matched video-audio pairs.
The updated 4 levels of visual feature $\{\widetilde{\mathbf{F}}_{v}^{\ell}\}_{\ell=1}^{4}$ are first projected and resized to construct a multi-scale feature pyramid compatible with the Mask2Former-style segmentation architecture~\cite{mask2former}.
These multi-scale visual features and the deepest audio features $\mathbf{F}_{a}^{4}$ are fed into the query-based segmentation decoder adopted from VCT~\cite{huang2025revisiting} to produce segmentation masks of sounding objects.
Bipartite matching is performed between prediction and ground-truth masks, and the model is optimized by the following loss function:
\begin{equation}
\mathcal{L}_{\mathrm{seg}}
=
\lambda_{\mathrm{cls}}\mathcal{L}_{\mathrm{cls}}
+
\lambda_{\mathrm{mask}}\mathcal{L}_{\mathrm{mask}}
+
\lambda_{\mathrm{dice}}\mathcal{L}_{\mathrm{dice}},
\label{eq:soa_total}
\end{equation}
where the three terms denote the classification loss, binary
cross-entropy mask loss, and Dice loss, respectively.

\section{Experiments}
\label{sec:experiments}

\newsavebox{\mainComparisonTableBox}
\newlength{\mainComparisonTableWidth}
\newsavebox{\vpoComparisonTableBox}

\begin{table*}[t]
\captionsetup{skip=0pt}
\caption{Comparison with state-of-the-art methods using the official evaluation metrics implemented by AVSBench~\cite{zhou2022avs}. Avg. denotes the mean of $\mathcal{M}_{J}$ and $\mathcal{M}_{F}$. For each metric, we compare the best DINOv3.AVS variant with the best prior method. The higher result is in \textbf{bold} and the other is \underline{underlined}.}
\label{tab:official_comparison}
\setlength{\tabcolsep}{6pt}
\centering
\setlength{\arrayrulewidth}{0.6pt}
\sbox{\mainComparisonTableBox}{
\footnotesize
\begin{tabular}{lcc*{9}{c}}
\hline
\multirow{2}{*}{Method}
& \multirow{2}{*}{Reference}
& \multirow{2}{*}{Backbone}
& \multicolumn{3}{c}{AVS-Semantic (AVSS)}
& \multicolumn{3}{c}{Single-Source (S4)}
& \multicolumn{3}{c}{Multi-Source (MS3)} \\
\cline{4-6}
\cline{7-9}
\cline{10-12}
& & &
Avg. & $\mathcal{M}_{J}$ & $\mathcal{M}_{F}$ &
Avg. & $\mathcal{M}_{J}$ & $\mathcal{M}_{F}$ &
Avg. & $\mathcal{M}_{J}$ & $\mathcal{M}_{F}$ \\
\hline\hline
TPAVI~\cite{zhou2022avs}
& ECCV'22 & PVT-v2
& 32.5 & 29.8 & 35.2
& 83.3 & 78.7 & 87.9
& 59.3 & 54.0 & 64.5 \\
AQFormer~\cite{huang2023discovering}
& IJCAI'23 & PVT-v2
& -- & -- & --
& 85.5 & 81.6 & 89.4
& 66.6 & 61.1 & 72.1 \\
ECMVAE~\cite{mao2023multimodal}
& ICCV'23 & PVT-v2
& -- & -- & --
& 85.9 & 81.7 & 90.1
& 64.3 & 57.8 & 70.8 \\
CATR~\cite{li2023catr}
& ACM MM'23 & PVT-v2
& 35.7 & 32.8 & 38.5
& 85.5 & 81.4 & 89.6
& 64.5 & 59.0 & 70.0 \\
AVSC~\cite{liu2023audio}
& ACM MM'23 & PVT-v2
& -- & -- & --
& 84.4 & 80.6 & 88.2
& 61.7 & 58.2 & 65.1 \\
BAVS~\cite{liu2024bavs}
& TMM'24 & Swin-B
& 35.6 & 33.6 & 37.5
& 86.3 & 82.7 & 89.8
& 62.8 & 59.6 & 65.9 \\
AVSBG~\cite{hao2024improving}
& AAAI'24 & PVT-v2
& -- & -- & --
& 86.1 & 81.7 & 90.4
& 61.0 & 55.1 & 66.8 \\
GAVS~\cite{wang2024prompting}
& AAAI'24 & ViT-B
& -- & -- & --
& 85.2 & 80.1 & 90.2
& 70.6 & 63.7 & 77.4 \\
AVSegFormer~\cite{gao2024avsegformer}
& AAAI'24 & PVT-v2
& 39.4 & 36.7 & 42.0
& 86.0 & 82.1 & 89.9
& 63.9 & 58.4 & 69.3 \\
UFE~\cite{liu2024unlabeled}
& CVPR'24 & PVT-v2
& -- & -- & --
& 86.8 & 83.2 & 90.4
& 66.5 & 62.0 & 70.9 \\
COMBO~\cite{yang2024cooperation}
& CVPR'24 & PVT-v2
& 44.1 & 42.1 & 46.1
& 88.3 & 84.7 & 91.9
& 65.2 & 59.2 & 71.2 \\
TeSO~\cite{wang2024textual}
& ECCV'24 & Swin-B
& 42.1 & 39.0 & 45.1
& 88.3 & 83.3 & 93.3
& 73.1 & 66.0 & 80.1 \\
SelM~\cite{li2024selm}
& ACM MM'24 & PVT-v2
& 44.1 & 41.3 & 46.9
& 87.4 & 83.5 & 91.2
& 65.8 & 60.3 & 71.3 \\
AVSBias~\cite{sun2024unveiling}
& ACM MM'24 & Swin-B
& 47.2 & 44.4 & 49.9
& 88.2 & 83.3 & 93.0
& 74.0 & 67.2 & 80.8 \\
AAVS~\cite{ma2024stepping}
& ECCV'24 & Swin-B
& 50.9 & 48.5 & 53.2
& 87.3 & 83.2 & 91.3
& 72.5 & 67.3 & 77.6 \\
ICF~\cite{zha2025implicit}
& ICCV'25 & PVT-v2
& 48.2 & 45.0 & 51.3
& \underline{90.1} & \underline{86.6} & \underline{93.5}
& 69.9 & 64.4 & 75.4 \\
VCT~\cite{huang2025revisiting}
& CVPR'25 & Swin-B
& \underline{53.4} & \underline{51.2} & \underline{55.5}
& 89.8 & 86.2 & 93.4
& \underline{74.5} & \underline{67.6} & \underline{81.4} \\
DGCM-AVS~\cite{fu2026depth}
& TMM'26 & PVT-v2
& 48.7 & 46.4 & 51.0
& 88.8 & 85.2 & 92.4
& 69.4 & 63.2 & 75.5 \\
\hline
\rowcolor{oursblue}
& -- & ViT-S/16
& 53.0 & 50.7 & 55.3
& 88.3 & 84.2 & 92.3
& 70.8 & 65.9 & 75.6 \\
\rowcolor{oursblue}
& -- & ViT-B/16
& 57.1 & 54.7 & 59.4
& 89.9 & 86.3 & 93.5
& 71.8 & 66.6 & 77.0 \\
\rowcolor{oursblue}
\multirow{-3}{*}{DINOv3.AVS (Ours)}
& -- & ViT-L/16
& \textbf{60.0} & \textbf{57.8} & \textbf{62.2}
& \textbf{90.8} & \textbf{87.4} & \textbf{94.1}
& \textbf{76.5} & \textbf{71.0} & \textbf{82.0} \\
\hline
\end{tabular}}
\global\mainComparisonTableWidth=\wd\mainComparisonTableBox
\resizebox{\linewidth}{!}{\usebox{\mainComparisonTableBox}}
\end{table*}

\begin{table}[!htbp]
\captionsetup{skip=1pt}
\caption{Comparison with several other methods on the AVSS subset of AVSBench using an alternative version of the evaluation metrics implemented by CAVP~\cite{chen2024unraveling}, which are denoted by $\mathcal{M}^{*}_{J}$ and $\mathcal{M}^{*}_{F}$. The higher result is in \textbf{bold} and the other is \underline{underlined}.}

\label{tab:dataset_level_comparison}
\setlength{\tabcolsep}{5pt}
\centering
\setlength{\arrayrulewidth}{0.6pt}

\resizebox{\linewidth}{!}{
\footnotesize
\begin{tabular}{lccccc}
\hline
Method & Reference & Backbone
& Avg. & $\mathcal{M}^{*}_{J}$ & $\mathcal{M}^{*}_{F}$ \\
\hline\hline

CAVP~\cite{chen2024unraveling}
& CVPR'24 & ResNet-50
& 51.3 & 44.7 & 57.8 \\

RAVS~\cite{liu2025robust}
& CVPR'25 & MiT-B5
& 65.7 & 60.8 & 70.6 \\

DDESeg~\cite{liu2025dynamic}
& CVPR'25 & MiT-B5
& 67.9 & 63.4 & 72.3 \\

BYOAVP~\cite{zhang2026bootstrap}
& CVPR'26 & Swin-B
& \underline{69.6} & \underline{64.7} & \underline{74.5} \\

\hline

\rowcolor{oursblue}
& -- & ViT-S/16
& 67.9 & 62.3 & 73.5 \\

\rowcolor{oursblue}
& -- & ViT-B/16
& 72.4 & 67.3 & 77.4 \\

\rowcolor{oursblue}
\multirow{-3}{*}{DINOv3.AVS (Ours)}
& -- & ViT-L/16
& \textbf{77.1} & \textbf{72.4} & \textbf{81.7} \\

\hline
\end{tabular}
}
\end{table}

\subsection{Dataset and Evaluation Metrics}
\label{sec:datasets_metrics}
We conduct experiments on AVSBench~\cite{zhou2022avs,zhou2025audio}, which contains the Single-Source (S4), Multi-Source (MS3), and AVS-Semantic (AVSS) subsets.
S4 and MS3 require class-agnostic segmentation of single and multiple sounding objects, respectively. 
AVSS further extends the benchmark with semantic annotations and requires models to categorize each sounding object. 
During the sounding-aware foreground alignment stage, we additionally use the training sets of VGG-SS~\cite{chen2021localizing} and AVATAR~\cite{choi2025whats}. 
Both datasets provide bounding-box annotations for audio-visual sound-source localization.

We follow AVSBench~\cite{zhou2022avs} to use $\mathcal{M}_{J}$ and $\mathcal{M}_{F}$ as evaluation metrics.
$\mathcal{M}_{J}$ is the Jaccard index between predictions and ground truth masks. 
$\mathcal{M}_{F}$ combines segmentation precision and recall and is computed as
$\mathcal{M}_{F} = \frac{(1+\beta^{2})\cdot\mathrm{Precision}\cdot\mathrm{Recall}}{\beta^{2}\cdot\mathrm{Precision}+\mathrm{Recall}}$, where $\beta^{2}=0.3$.
We follow the official AVSBench metric implementation, which is adopted by most previous methods.
Several other methods adopt an alternative metric implementation provided by CAVP~\cite{chen2024unraveling}.
Since the two implementations yield substantially different numerical results, we compare our method separately with methods adopting the corresponding implementation.

We also evaluate our method on VPO~\cite{chen2024unraveling}, a synthetic audio-visual segmentation benchmark with single-source (VPO-SS), multi-source (VPO-MS), and multi-source multi-instance (VPO-MSMI) subsets.
On VPO, we follow the metric implementation of CAVP~\cite{chen2024unraveling} and use stereo audio during training.

\subsection{Implementation Details}
\label{sec:implementation}
Three variations of DINOv3~\cite{simeoni2025dinov3}, \textit{i.e.}, ViT-S/16, ViT-B/16, and ViT-L/16 pretrained on
LVD-1689M~\cite{simeoni2025dinov3} are adopted as visual encoders, and HTS-AT~\cite{htsat} pretrained on AudioSet~\cite{gemmeke2017audioset} is used as the audio encoder. 
The DINOv3 trunk and HTS-AT encoder remain frozen during training.
Each adapter comprises $24$ low-rank experts, evenly divided into visual, audio, and synergistic groups with $8$ experts per group, and each expert with a dimension of $64$.
For both stages, the input size is $384\times384$ following VCT~\cite{huang2025revisiting}, and the initial learning rate and weight decay are set to $1\times10^{-4}$ and $0.05$, respectively.
The sounding-aware foreground alignment stage is trained for $4.5$K iterations with a batch size of $8$ and the AdamW optimizer.
The foreground contrastive loss and audio-conditioned margin loss are weighted by $1.0$ and $0.25$, respectively.
The classification, binary cross-entropy, and Dice losses during the segmentation-oriented adaptation stage are weighted by $2.0$, $5.0$, and $5.0$, respectively.
The batch sizes for the S4, MS3, and AVSS subsets are set to $2$, $2$, and $8$, and the models are trained for $45$K, $40$K, and $50$K iterations.

\begin{table*}[t]
\captionsetup{skip=0pt}
\caption{Comparison with state-of-the-art methods on the VPO benchmark~\cite{chen2024unraveling}. Avg. denotes the mean of $\mathcal{M}_{J}$ and $\mathcal{M}_{F}$. For each metric, we compare the best DINOv3.AVS variant with the best prior method. The higher result is in \textbf{bold} and the other is \underline{underlined}.}
\label{tab:vpo_comparison}
\centering
\setlength{\tabcolsep}{2.5pt}
\setlength{\arrayrulewidth}{0.6pt}
\newcommand{\vpoComparisonTable}{%
\begin{tabular}{lccc*{9}{c}}
\hline
\multirow{2}{*}{Method} & \multirow{2}{*}{Reference}
& \multirow{2}{*}{\shortstack{Visual\\Backbone}} & \multirow{2}{*}{\shortstack{Audio\\Backbone}}
& \multicolumn{3}{c}{VPO-SS}
& \multicolumn{3}{c}{VPO-MS}
& \multicolumn{3}{c}{VPO-MSMI} \\
\cline{5-7}
\cline{8-10}
\cline{11-13}
& & & &
Avg. & $\mathcal{M}_{J}$ & $\mathcal{M}_{F}$ &
Avg. & $\mathcal{M}_{J}$ & $\mathcal{M}_{F}$ &
Avg. & $\mathcal{M}_{J}$ & $\mathcal{M}_{F}$ \\
\hline\hline
AVSBench~\cite{zhou2022avs} & ECCV'22 & PVT-v2 & VGGish
& 44.6 & 41.6 & 47.6 & 45.7 & 42.3 & 49.1 & 43.2 & 40.0 & 46.3 \\
AVSegFormer~\cite{gao2024avsegformer} & AAAI'24 & PVT-v2 & VGGish
& 46.0 & 43.8 & 48.1 & 43.7 & 47.3 & 40.1 & 50.0 & 47.2 & 52.7 \\
CAVP~\cite{chen2024unraveling} & CVPR'24 & ResNet-50 & VGGish
& 67.0 & 58.8 & 75.2 & 61.3 & 53.2 & 69.4 & 56.5 & 48.2 & 64.8 \\
CPM~\cite{chen2024cpm} & ECCV'24 & ResNet-50 & VGGish
& 73.5 & 67.1 & 79.9 & 72.9 & 65.9 & 79.9 & 68.1 & 60.6 & 75.6 \\
DDESeg~\cite{liu2025dynamic} & CVPR'25 & MiT-B5 & HTS-AT
& 74.4 & 67.6 & 81.2 & 74.3 & 67.6 & 81.0 & 68.4 & 62.1 & 74.7 \\
RAVS~\cite{liu2025robust} & CVPR'25 & MiT-B5 & HTS-AT
& 75.0 & 68.0 & 81.9 & 73.5 & 67.0 & 80.0 & 69.3 & 61.9 & 76.7 \\
BYOAVP~\cite{zhang2026bootstrap} & CVPR'26 & Swin-B & CLAP
& \underline{75.5} & \underline{68.8} & \underline{82.1}
& \underline{77.2} & \underline{71.9} & \underline{82.4}
& \underline{71.5} & \underline{65.8} & \underline{77.2} \\
\hline
\rowcolor{oursblue}
& -- & ViT-S/16 & HTS-AT
& 80.0 & 74.7 & 85.3
& 80.8 & 75.5 & 86.1
& 75.8 & 70.0 & 81.7 \\
\rowcolor{oursblue}
& -- & ViT-B/16 & HTS-AT
& 84.0 & \textbf{79.7} & 88.4
& 85.0 & 80.7 & 89.2
& 78.9 & 73.2 & 84.6 \\
\rowcolor{oursblue}
\multirow{-3}{*}{DINOv3.AVS (Ours)}
& -- & ViT-L/16 & HTS-AT
& \textbf{84.0} & 79.6 & \textbf{88.4}
& \textbf{85.5} & \textbf{81.5} & \textbf{89.5}
& \textbf{79.5} & \textbf{74.4} & \textbf{84.6} \\
\hline
\end{tabular}}
\sbox{\vpoComparisonTableBox}{\footnotesize\vpoComparisonTable}
\setlength{\tabcolsep}{\dimexpr\tabcolsep+(\mainComparisonTableWidth-\wd\vpoComparisonTableBox)/26\relax}
\resizebox{\linewidth}{!}{\footnotesize\vpoComparisonTable}
\end{table*}

\subsection{Comparison with State-of-the-Art Methods}
\label{sec:sota_comparison}
As shown in Table~\ref{tab:official_comparison}, DINOv3.AVS with ViT-L/16 achieves the highest average score across all three AVSBench settings, demonstrating its effectiveness for both binary and semantic audio-visual segmentation.
The improvement is particularly pronounced on the challenging AVSS subset, where our method reaches an average score of $60.0\%$ and surpasses the previous best method VCT by $6.6\%$.
On S4 and MS3, DINOv3.AVS further improves the best average scores to $90.8\%$ and $76.5\%$, respectively.
Notably, the 3.4\% improvement in $\mathcal{M}_{J}$ on MS3 indicates that our method more completely localizes sounding objects in complex multi-source scenes.
In addition, the continuous performance improvements from ViT-S to ViT-L variant across the three subsets suggest that DINOv3.AVS can further benefit from stronger pretrained dense visual representations.

As shown in Table~\ref{tab:dataset_level_comparison}, our DINOv3.AVS with ViT-L backbone still achieves the highest average score, substantially outperforming the previous best method BYOAVP by $7.5\%$.
These consistent gains demonstrate the effectiveness of DINOv3.AVS in enhancing object-level audio-visual correspondence and pixel-level sounding object segmentation.

Table~\ref{tab:vpo_comparison} further compares methods on the VPO benchmark.
DINOv3.AVS with ViT-L/16 achieves the highest average scores across all three subsets, improving the average score over BYOAVP by $8.5\%$, $8.3\%$, and $8.0\%$ on VPO-SS, VPO-MS, and VPO-MSMI, respectively.

\subsection{Ablation Studies}
\label{sec:ablation}
We conduct ablation studies on the AVSS subset of AVSBench using DINOv3 ViT-S/16 as the visual backbone to verify the effectiveness of the main designs in our method. We additionally evaluate model components, adapter architecture, and training schedule on VPO-MSMI in Table~\ref{tab:component_ablation}.

\begin{table}[!htbp]
\captionsetup{skip=0pt}
\caption{Ablation study of model components, adapter design, and training strategy on AVSS and VPO-MSMI.} %
\label{tab:component_ablation}
\centering
\footnotesize
\setlength{\tabcolsep}{2pt}
\begin{tabular*}{\columnwidth}{@{\extracolsep{\fill}}l*{6}{c}@{}}
\hline
\multirow{2}{*}{Model Setting} & \multicolumn{3}{c}{AVSS}
& \multicolumn{3}{c}{VPO-MSMI} \\
\cline{2-4}
\cline{5-7}
& Avg. & $\mathcal{M}_{J}$ & $\mathcal{M}_{F}$
& Avg. & $\mathcal{M}_{J}$ & $\mathcal{M}_{F}$ \\
\hline\hline
DINOv3 Baseline
& 48.2 & 46.1 & 50.4
& 69.1 & 63.3 & 74.9 \\

\rowcolor{gray!11}
\multicolumn{7}{l}{\textit{Adaptation only: Adapter design}}\\

MCMoE Adapter
& \textbf{51.9} & \textbf{49.6} & \textbf{54.1}
& \textbf{74.2} & \textbf{68.3} & \textbf{80.1} \\

MLP Adapter
& 50.3 & 48.0 & 52.5
& 72.6 & 67.4 & 77.8 \\

Plain MoE Adapter
& 50.1 & 47.8 & 52.5
& 73.2 & 67.0 & 79.4 \\

\rowcolor{gray!11}
\multicolumn{7}{l}{\textit{Alignment and Adaptation: Training strategy}}\\

Joint Training
& 51.0 & 48.7 & 53.3
& 73.9 & 68.9 & 79.0 \\

ATA Training
& \textbf{53.0} & \textbf{50.7} & \textbf{55.3}
& \textbf{75.8} & \textbf{70.0} & \textbf{81.7} \\
\hline
\end{tabular*}
\end{table}

\textbf{Component analysis.}
We report the component and training-schedule ablations in Table~\ref{tab:component_ablation} to examine the contributions of the MCMoE adapter and ATA strategy.
In the first row, the DINOv3 baseline removes both designs and directly performs segmentation-oriented adaptation on the frozen DINOv3 backbone. 
Inserting MCMoE adapters increases the average score from $48.2\%$ to $51.9\%$ on AVSS and from $69.1\%$ to $74.2\%$ on VPO-MSMI.
Such gain demonstrates that separating visual preservation, audio conditioning, and cross-modal interaction into modality-customized expert pathways facilitates the adaptation of DINOv3 to audio-conditioned segmentation.
Adding the sounding-aware foreground alignment stage to perform prealignment between input audio and sounding visual representations brings further gains in both metrics on both datasets.
This result shows that explicit foreground audio-visual alignment benefits both sounding-region localization and boundary delineation.
Overall, the full model improves $\mathcal{M}_{J}$ and $\mathcal{M}_{F}$ over the DINOv3 baseline by $4.6\%$ and $4.9\%$ on AVSS, and by $6.7\%$ and $6.8\%$ on VPO-MSMI, respectively, confirming that ATA provides complementary benefits to MCMoE.

\textbf{Adapter design.}
To assess the contribution of modality-customized routing, we replace single-stage MCMoE with a modality-agnostic Plain MoE that retains the same number and dimensionality of experts and employs top-$k$ expert selection. Plain MoE achieves 50.1\% Avg on AVSS, slightly below the MLP adapter at 50.3\%, and 73.2\% Avg on VPO-MSMI, only 0.6\% above the MLP, showing that simply introducing experts does not yield stable gains. In contrast, single-stage MCMoE reaches 51.9\% and 74.2\% Avg on AVSS and VPO-MSMI, improving over Plain MoE by 1.8\% and 1.0\% and over the MLP adapter by 1.6\% on both datasets. These results show that the improvement comes from modality-customized expert specialization for visual, audio, and synergistic interactions, rather than from increasing the number of experts alone. The limited gains of both the lightweight MLP and modality-agnostic MoE further establish the necessity and effectiveness of the proposed MCMoE design.
\begin{figure*}[t]
    \centering
    \includegraphics[width=\linewidth]{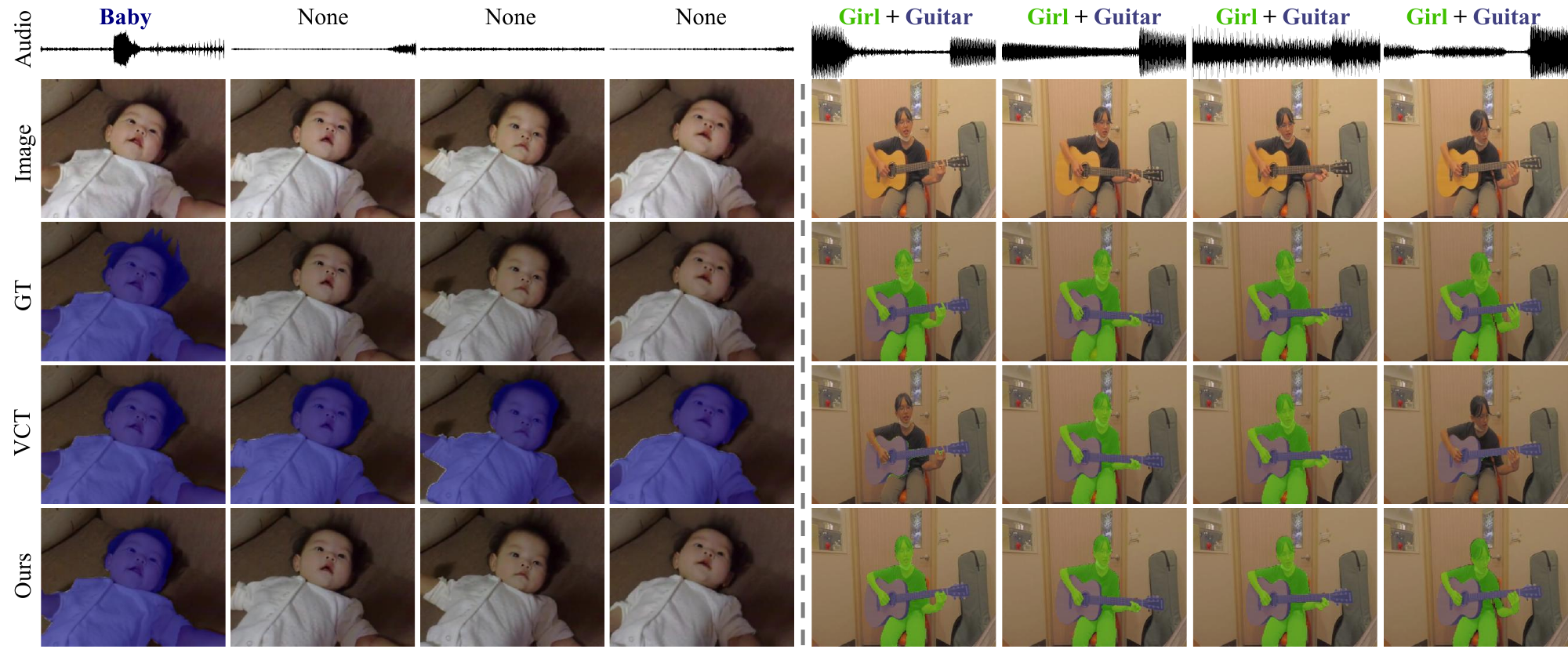}
    \captionsetup{skip=0pt}
    \caption{Qualitative comparison on the AVSS subset. Rows show the audio waveforms and active audio labels, ground truth masks, VCT predictions, and our predictions. Colors denote sounding-object categories on AVSS.}
    \label{fig:qualitative}
\end{figure*}

\textbf{Training strategy.}
To examine whether foreground alignment needs to be learned as a separate stage, we additionally evaluate a joint-training variant in Table~\ref{tab:component_ablation}. For the AVSS experiment, this variant keeps the VGG-SS, AVATAR, and AVSS training data available throughout a single training stage and jointly optimizes the alignment and segmentation objectives. It reaches $\mathcal{M}_{J}=48.7\%$ and $\mathcal{M}_{F}=53.3\%$ on AVSS, improving over the baseline but remaining below the two-stage model by $2.0\%$ in both metrics. On VPO-MSMI, joint training reaches $\mathcal{M}_{J}=68.9\%$ and $\mathcal{M}_{F}=79.0\%$, while the two-stage model obtains $70.0\%$ and $81.7\%$. This gap indicates that the improvement of ATA does not simply arise from incorporating additional training data, but from explicitly decoupling foreground correspondence learning from segmentation-oriented adaptation.

\begin{table}[!htbp]
\captionsetup{skip=0.5pt}
\caption{Ablation study of expert groups of different modality in MCMoE on AVSS.}
\label{tab:modality_ablation}
\centering
\footnotesize
\begin{tabular}{cccc}
\hline
Expert Groups & Avg. & $\mathcal{M}_{J}$ & $\mathcal{M}_{F}$ \\
\hline\hline
Visual only & 51.4 & 49.1 & 53.6 \\
Visual+Audio & 51.9 & 49.5 & 54.3 \\
Visual+Audio+Synergistic (MCMoE)& \textbf{53.0} & \textbf{50.7} & \textbf{55.3} \\
\hline
\end{tabular}
\end{table}

\textbf{Modality-customized experts.}
Table~\ref{tab:modality_ablation} examines the roles of the three expert groups in MCMoE.
Using visual experts alone achieves $49.1\%$ $\mathcal{M}_{J}$ and $53.6\%$ $\mathcal{M}_{F}$, showing that the pretrained visual priors of DINOv3 already provide a strong basis for segmentation.
Adding audio experts improves $\mathcal{M}_{J}$ and $\mathcal{M}_{F}$ by $0.4\%$ and $0.7\%$, showing that a dedicated audio pathway helps better impose audio conditions on the visual representations.
Using all three groups of experts further improves the two metrics by $1.2\%$ and
$1.0\%$ and obtains the best overall performance, validating their complementary roles in visual prior preservation, audio conditioning, and cross-modal interaction modeling.

\begin{table}[!htbp]
\captionsetup{skip=0.5pt}
\caption{Ablation study of the alignment objectives in the sounding-aware foreground alignment stage.}
\label{tab:alignment_loss_ablation}
\centering
\footnotesize
\begin{tabular}{ccccc}
\hline
$\mathcal{L}_\mathrm{con}$ & $\mathcal{L}_\mathrm{margin}$
& Avg. & $\mathcal{M}_{J}$ & $\mathcal{M}_{F}$ \\
\hline\hline
& & 51.9 & 49.6 & 54.1 \\
$\checkmark$ &  & 52.1 & 49.8 & 54.3 \\
 & $\checkmark$ & 52.3 & 49.9 & 54.6 \\
$\checkmark$ & $\checkmark$
& \textbf{53.0} & \textbf{50.7} & \textbf{55.3} \\
\hline
\end{tabular}
\end{table}

\textbf{Alignment objectives.}
Table~\ref{tab:alignment_loss_ablation} evaluates the two objectives for sounding-aware foreground alignment. Each objective improves over the MCMoE baseline, with the audio-conditioned margin loss providing a slightly larger gain by contrasting globally sampled mismatched audio. Combining both objectives achieves the best average score of $53.0\%$, improving $\mathcal{M}_{J}$ and $\mathcal{M}_{F}$ by $1.1\%$ and $1.2\%$, respectively, and confirming their complementary supervision.

\subsection{Qualitative Analysis}
\label{sec:qualitative}

As shown in Figure~\ref{fig:qualitative}, we compare the qualitative results of our model with those of VCT. The audio annotations indicate that the baby is sounding only in the first frame, whereas the girl and guitar remain active throughout the second sequence. Our model suppresses the baby after it becomes silent and recovers both the audible girl and guitar, while VCT produces false positives or misses foreground regions. These results show that our model can distinguish changes in sounding status even when the visual content remains similar. Better use of temporal audio context suppresses silent objects and preserves sounding regions, complementing quantitative gains and highlighting the spatial guidance provided by foreground alignment.

\section{Conclusion}
\label{sec:conclusion}

In this work, we propose DINOv3.AVS to progressively adapt the dense
visual representations of DINOv3 to audio-visual segmentation.
Specifically, MCMoE employs visual, audio, and synergistic experts to
preserve visual structures, inject sound-conditioned cues, and model
cross-modal interactions, respectively. Their complementary features
transform the frozen visual representation into an audio-conditioned
multimodal representation. We further introduce ATA to decouple
foreground-level sound-target alignment from pixel-level segmentation
adaptation. It first establishes explicit correspondence between the
input audio and sounding foregrounds and then adapts the aligned
representations to complete object regions and fine-grained boundaries.
Extensive experiments on the AVSBench and VPO datasets demonstrate that DINOv3.AVS achieves state-of-the-art performance.

{
    \small
    \bibliographystyle{ieeenat_fullname}
    \bibliography{main}
}

\end{document}